\documentclass[10pt,twocolumn,letterpaper]{article}
\usepackage[pagenumbers]{cvpr}
\definecolor{cvprblue}{rgb}{0.21,0.49,0.74}
\usepackage[breaklinks,colorlinks,allcolors=cvprblue]{hyperref}
\usepackage{tabularx}
\hypersetup{
  pdftitle={Learning to Understand Specified 3D Coordinate Systems for Spatial Reasoning and Action},
  pdfauthor={Xueying Jiang, Wenhao Li, Quanhao Qian, Shijian Lu, Gongjie Zhang, Ran Xu}
}

\title{Learning to Understand Specified 3D Coordinate Systems \\ for Spatial Reasoning and Action}

\author{
  Xueying Jiang$^{1}$\quad Wenhao Li$^{1}$\quad Quanhao Qian$^{2,3}$\\
  Shijian Lu$^{1,*}$\quad Gongjie Zhang$^{4,*}$\quad Ran Xu$^{2,3,*}$\\[3pt]
  {\normalsize $^{1}$Nanyang Technological University\quad $^{2}$DAMO Academy, Alibaba Group}\\
  {\normalsize $^{3}$HuPan Lab\quad $^{4}$Alibaba Group}
}

\begin{document}
\maketitle
\begingroup
\renewcommand{\thefootnote}{\fnsymbol{footnote}}
\footnotetext[1]{Corresponding authors.}
\endgroup
\begin{abstract}
Understanding 3D scenes and manipulating objects require specified coordinate systems to express spatial relations and movements. The same physical relations and movements can have different representations across coordinate systems. Our empirical studies show that correct natural-language descriptions do not ensure correct coordinate-based directions, and the same physical manipulation task can succeed or fail under different coordinate systems. Broader evaluations reveal a substantial gap between open-source models and proprietary models, where tasks like numerical prediction and Push-T manipulation remain challenging to both. To evaluate and improve coordinate comprehension, we introduce 3DCoordBench, covering multiple-choice spatial questions, numerical prediction of translation and rotation, and robotic manipulation on the Push-T task. 3DCoordBench covers different coordinate conventions and perturbed variants, encouraging models to follow the specified coordinates when generating geometric answers and manipulation actions. Moreover, we design a training pipeline combining supervised fine-tuning and reinforcement learning with our designed rewards to improve models' robustness across specified coordinate systems. Experiments show that our benchmark improves spatial relation recognition, translation and rotation estimation, and goal-directed object manipulation under specified coordinate systems. Code and data will be released.
\end{abstract}
\section{Introduction}
\label{sec:intro}

\begin{figure*}[t]
    \centering
    \includegraphics[width=0.8\textwidth]{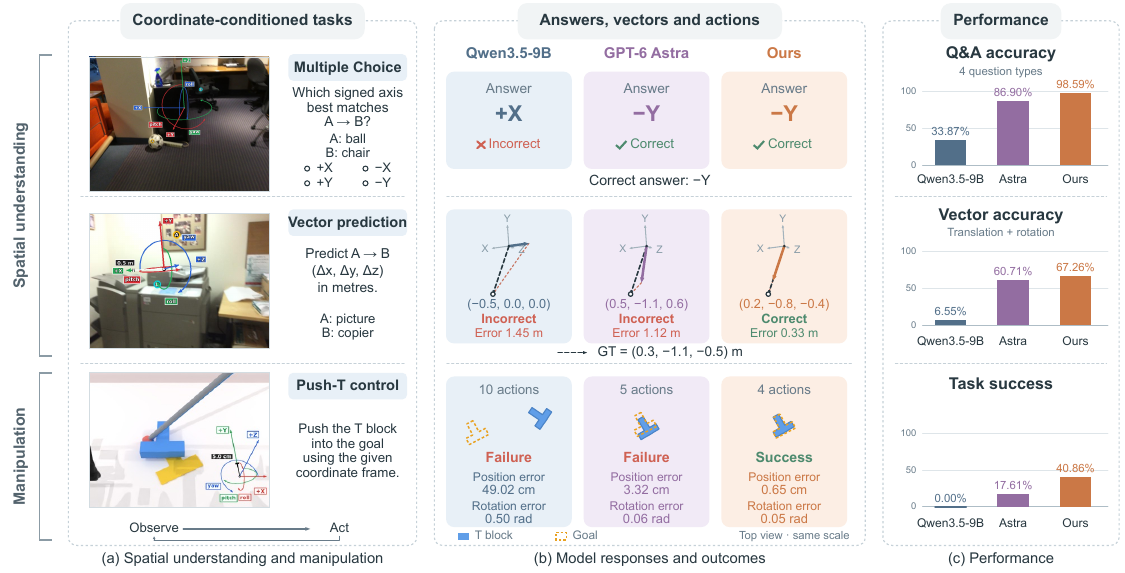}
    \caption{Spatial understanding and manipulation under specified 3D coordinate systems. (a) Spatial understanding covers directions, relative positions, and rotations through multiple-choice questions and numerical prediction, while the Push-T task evaluates object manipulation. Both require comprehending visually specified coordinate systems. (b) Model output comparisons show direction and translation-vector predictions for spatial understanding and final object states for Push-T. (c) Selection accuracy over the four selection tasks (direction and vector selection for translation and rotation), numerical prediction accuracy over the two numerical tasks (translation- and rotation-vector prediction), and task success rates on Push-T.}
    \label{fig:motivation}
\end{figure*}

Understanding 3D scenes supports reasoning about object relations, translations, and intended movements. 3D coordinate systems define the origin and axes for expressing these relations and movements. However, applications adopt different conventions, including OpenCV/OpenGL camera~\cite{nerfstudioCoordinateConventions}, ROS body~\cite{foote2010rep103}, and Blender world frames~\cite{blenderManualAxes}. The same scene or movement thus has different coordinate representations, requiring models to express spatial relations and actions in user-specified coordinates.

Multimodal large language models (MLLMs) may describe spatial relations correctly in natural language yet fail to express them in specified coordinates. Their manipulation outcomes can also differ across coordinate systems. We examine these limitations through empirical studies in Section~\ref{sec:empirical}. In the first study, the model correctly describes the required movement direction in natural language and states the object's height should remain unchanged, yet selects a direction with a physically vertical component in the coordinate-based question. In the second study, with identical physical initial states and goals, the model fails after ten pushes under OpenCV coordinates but succeeds with one push under Blender world coordinates. These observations show that correct natural-language descriptions and success under one coordinate system do not ensure correct coordinate-based predictions or actions.

To achieve accurate spatial understanding and goal-directed manipulation, models must answer multiple-choice spatial questions, make numerical predictions, and perform actions under specified coordinate systems. Figure~\ref{fig:motivation} illustrates spatial understanding and manipulation tasks in (a), model outputs in (b), and performance in (c). Our evaluation reveals a substantial open-source performance gap across multiple-choice spatial questions, numerical prediction, and manipulation. A representative open-source model, Qwen3.5-9B, struggles even with multiple-choice questions, while GPT-6 Astra answers them more accurately but remains limited in numerical prediction and Push-T manipulation. Recognizing spatial relations is therefore insufficient for accurate geometric prediction and goal-directed action under specified coordinates. Moreover, GPT-6 Astra's weights are unavailable for direct adaptation or independent deployment. These limitations motivate improving open-source models' coordinate comprehension.

To this end, we introduce 3DCoordBench to evaluate and improve spatial understanding and manipulation under visually specified coordinate systems. The benchmark covers coordinate conventions and perturbed variants. This design encourages models to follow the specified coordinate definitions when generating answers and manipulation actions. Specifically, 3DCoordBench evaluates spatial understanding through multiple-choice spatial questions and numerical prediction of translation and rotation. Manipulation extends Push-T~\cite{chi2023diffusionpolicy} to these coordinate systems, requiring models to push a T-shaped object to the target position and orientation through actions expressed in the specified coordinates. We also design a training pipeline using supervised fine-tuning (SFT) followed by reinforcement learning (RL) with our designed rewards. SFT connects visual coordinate cues with geometric answers and manipulation actions, while RL uses geometric accuracy and execution outcomes to improve robustness across specified coordinate systems.

Our contributions are summarized as follows. First, two empirical studies distinguish natural-language spatial understanding from coordinate comprehension, showing how coordinate errors affect direction selection and action generation. Second, we introduce 3DCoordBench, which covers different coordinate conventions and perturbed variants. This design encourages models to follow the specified coordinates when expressing spatial relations and generating manipulation actions. We design a training pipeline combining SFT and RL with our designed rewards to improve robustness across specified coordinate systems. Third, models trained on 3DCoordBench outperform open-source and proprietary baselines in overall spatial understanding accuracy and Push-T success rate.
\section{Related Work}
\label{sec:related}

\subsection{3D Spatial Understanding and Evaluation}
\label{sec:related_spatial}

3D spatial understanding helps models understand scene geometry, object relations, and changes in viewpoint or object configuration. Existing methods use explicit 3D representations, position-aware features, or geometric supervision. First, point-cloud features support scene description, localization, and task decomposition in 3D-LLM~\cite{hong2023threedllm}, interactive grounding in LL3DA~\cite{chen2024ll3da}, and language-guided segmentation in 3D-LLaVA~\cite{deng2025threedllava}. Alternatively, LLaVA-3D~\cite{zhu2025llavathreed} and Video-3D LLM~\cite{zheng2025videothreedllm} attach 3D positions to image or video features for grounding and description. Building on scene understanding, spatial question answering connects geometry with language~\cite{azuma2022scanqa,ma2023sqa3d}. SpatialVLM~\cite{chen2024spatialvlm} uses geometry-derived supervision, while SpatialRGPT~\cite{cheng2024spatialrgpt}, SpatialBot~\cite{cai2025spatialbot}, and SpatialPrompt~\cite{liao2024spatialprompt} use depth and scale cues. Beyond input cues, 3DThinker~\cite{chen2026think3d} and Imagine3D-LLM~\cite{jung2026imaginethreedllm} learn geometric representations through feature alignment and 3D reconstruction, respectively. SpatialSpeak~\cite{cao2026spatialspeak} further trains spatial CoT to derive quantitative answers from intermediate geometric estimates.

Spatial understanding benchmarks assess image-based spatial judgments~\cite{fu2024blink,tong2024cambrian}, perception and reasoning~\cite{zhang2025spar,jia2026omnispatial,wu2026spatialscore}, and integration across images or video~\cite{yang2025thinking,yang2026mmsibench,wang2025mindcube}. Other benchmarks test relative positions and orientations in 3DSRBench~\cite{ma2025threedsrbench} and SpatiaLab~\cite{wasi2026spatialab}, numerical geometry and trajectories in Embodied3DBench~\cite{zhang2026embodied3dbench}, and predictions after object transformations in SpaceCast-Bench~\cite{li2026spacecast}. Our proposed 3DCoordBench evaluates whether models can correctly answer multiple-choice spatial questions and predict translation vectors and rotation angles when the visually specified coordinate system changes.

\begin{figure*}[!t]
    \centering
    \includegraphics[width=0.8\textwidth]{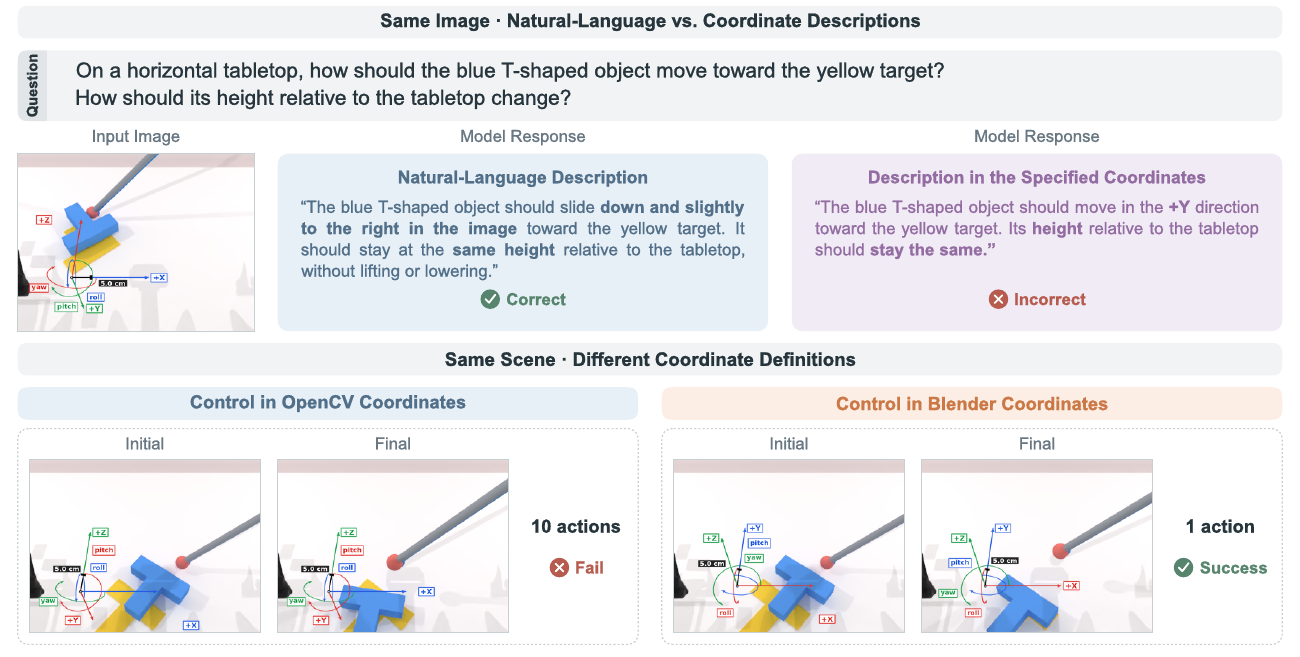}
    \caption{Empirical studies of coordinate comprehension with GPT-6 Astra. Top, a correct natural-language description contrasts with an incorrect $+Y$ direction that violates the stated height constraint. Bottom, from the same physical initial state, GPT-6 Astra fails to reach the goal after ten pushes under OpenCV coordinates but succeeds with one push under Blender world coordinates.}
    \label{fig:empirical}
\end{figure*}

\subsection{Spatial Reasoning for Robotic Manipulation}
\label{sec:related_manipulation}

Robotic manipulation connects spatial reasoning with action execution through visual action selection, geometric control, and feedback-based correction. For visual action selection, PIVOT~\cite{nasiriany2024pivot} compares annotated candidates, while MOKA~\cite{fang2024moka} and RoboPoint~\cite{yuan2025robopoint} predict keypoints or manipulation points. For geometric control, value maps~\cite{huang2023voxposer}, keypoint constraints~\cite{huang2025rekep}, and 2D or 3D trajectories~\cite{li2025hamster,hwang2026hamster3d} guide motion generation, while SpatialVLA~\cite{qu2025spatialvla} integrates 3D positions and spatial action grids into policies. Feedback-based methods use rendered images or execution results to refine object poses or robot actions. VLMPose~\cite{baik2026vlmpose} updates object poses using visualized object-centered coordinate systems and rendered feedback before robot motion planning. MotorMind~\cite{li2026motormind} revises numerical translations and rotations in robot base coordinates using execution feedback.

To evaluate manipulation capabilities, RLBench~\cite{james2020rlbench} provides diverse visual manipulation tasks, CALVIN~\cite{mees2022calvin} tests language-conditioned long-horizon manipulation, and LIBERO~\cite{liu2023libero} studies knowledge transfer across spatial arrangements, objects, and goals. RoboTwin 2.0~\cite{chen2026robotwin} provides a bimanual manipulation benchmark with structured domain randomization. Our Push-T task evaluates coordinate comprehension through numerically specified push actions and correction from post-execution images. Furthermore, varying the visually specified coordinate system tests how its definition affects action generation and task completion.

\subsection{Viewpoint and Coordinate Understanding}
\label{sec:related_coordinates}

Spatial relations can be described from different viewpoints, while positions and movements can be expressed in different coordinate systems. Existing work evaluates performance under these changes and develops ways to specify the viewpoint or coordinate system for model predictions. For evaluation, benchmarks vary viewpoint, object-centered perspective, or spatial convention~\cite{zhang2025comfort,zhang2026spinbench,li2025viewspatial,song2025robospatial,luo2026frameevidence}. MultiView-Bench~\cite{zhang2026multiviewbench} uses visible global-axis orientations, while XVR~\cite{jeong2026xvr} tests cross-view correspondence and viewpoint localization. To specify the required viewpoint or coordinate system, methods use perspective-conditioned scene abstractions or maps~\cite{lee2025apc,jang2026sympl,li2026omniview}, numerical agent poses~\cite{li2026egoalign}, or a selected camera that defines the output coordinate system~\cite{li2026coordrefer}. Visual and programmatic interfaces render projected axes in LeRF~\cite{xiao2026lerf} or expose object poses and coordinate-transformation operators~\cite{chen2026spatialcode,sun2026cross}. In 3DCoordBench, we evaluate whether models follow visually specified coordinate systems when producing categorical and continuous geometric answers.
\section{Empirical Study}
\label{sec:empirical}

Robotic manipulation requires models to express actions in the specified coordinate system. Because the same physical movement can have different coordinate representations, models must connect spatial judgments with coordinate definitions. We examine this ability in Push-T by comparing natural-language and coordinate-based descriptions of the same movement and testing task execution from identical physical initial states under different coordinate systems.

\subsection{Natural Language vs. Specified Coordinates}
\label{sec:empirical_descriptions}

We first examine whether a model that correctly describes a movement in natural language can also express it in the specified coordinate system. For the observation shown in Figure~\ref{fig:empirical} (top), the task specifies a horizontal tabletop and asks how the blue T-shaped object should move toward the yellow target and how its height should change. We compare the model's plain-language description using image directions without axis labels with its coordinate-based answer, expressed as a signed axis or a combination of two signed axes in the specified coordinate system.

In its natural-language answer, the model correctly states that the object should ``slide down and slightly to the right in the image'' without changing height. In the coordinate-based answer, however, it selects $+Y$ while again stating that the height should remain unchanged. Here, $+Y$ points vertically downward, whereas the required tabletop movement is primarily along $-Z$. The selected axis therefore contradicts both the required motion and the stated height constraint. This conflict arises in signed-direction selection alone, without estimating translation magnitude or planning robot contact. Evaluating only the natural-language answer would therefore miss the coordinate error.

\subsection{Manipulation across Coordinate Systems}
\label{sec:empirical_manipulation}

We next compare two Push-T episodes with identical world-coordinate initial poses of the object, target, and robot hand, and the same physical goal. The specified coordinate systems differ in axis directions and origin, and the model must express its actions in the specified system. As shown in Figure~\ref{fig:empirical} (bottom), the model fails after ten executed pushes under OpenCV coordinates but completes the task with one push under Blender world coordinates. Success under one coordinate system therefore does not ensure success on the same physical task under another. 

Together, these observations motivate evaluating both coordinate-based spatial understanding and manipulation, and improving open-source models' comprehension of specified coordinate systems.

\section{Benchmark Construction and Task Design}
\label{sec:benchmark}

\begin{figure*}[t]
    \centering
    \includegraphics[width=0.8\textwidth]{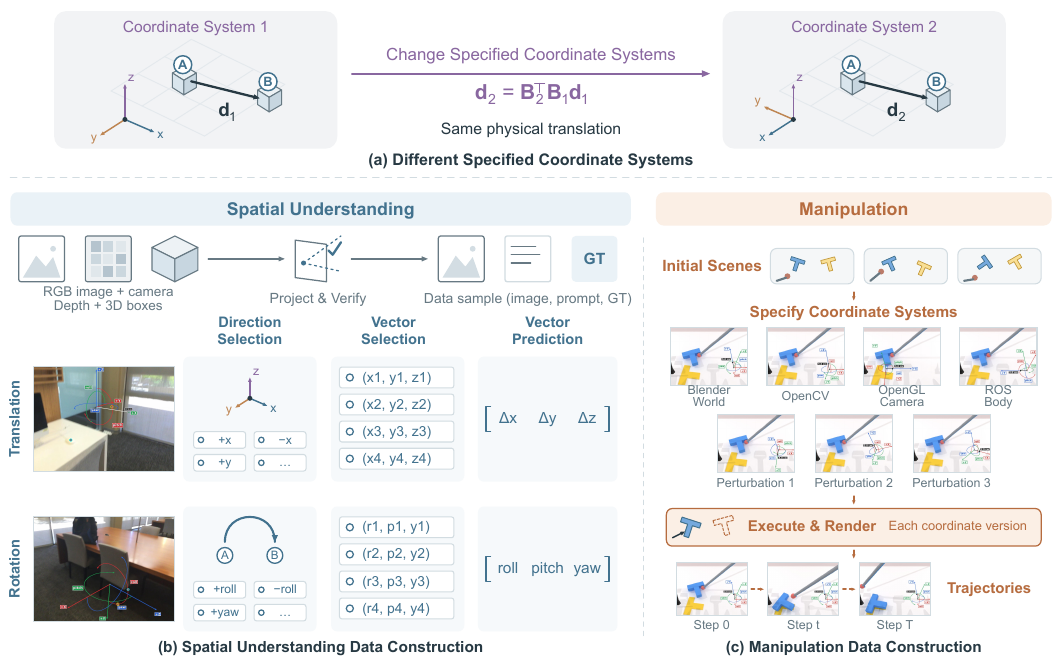}
    \caption{Overview of 3DCoordBench. (a) The same physical translation has different vector representations under different specified coordinate systems. (b) Spatial understanding includes direction selection, vector selection, and vector prediction for translation and rotation. We use RGB images, camera parameters, depth, and 3D object boxes for geometric projection and visibility checks, then pair annotated images with task prompts and ground-truth answers. (c) Manipulation uses four fixed coordinate conventions and three perturbed variants for each scene, with actions executed and observations rendered separately for each version.}
    \label{fig:benchmark}
\end{figure*}

\subsection{Problem Definition}
\label{sec:benchmark_tasks}

3DCoordBench evaluates spatial understanding on ScanNet~\cite{dai2017scannet} images and manipulation in a simulated Push-T task~\cite{chi2023diffusionpolicy}. Each task provides a visual observation, coordinate cues, and a geometric question or manipulation goal. Models must express their answers or actions under the specified coordinate systems. Spatial understanding requires one geometric answer, while manipulation requires successive actions guided by visual feedback.

As illustrated in Figure~\ref{fig:benchmark}(a), the same physical translation can have different coordinate representations. For example, the matrices $\mathbf{B}_1,\mathbf{B}_2\in\mathbb{R}^{3\times3}$ describe the axis directions of two coordinate systems. The three columns of each matrix point along its positive $x$-, $y$-, and $z$-axes. The vectors $\mathbf{d}_1$ and $\mathbf{d}_2$ represent the same physical translation in these two coordinate systems, respectively. When both systems use the same length unit, these vectors satisfy:
\begin{equation}
    \mathbf{d}_2
    =
    \mathbf{B}_2^{\top}\mathbf{B}_1\mathbf{d}_1.
    \label{eq:coordinate_displacement}
\end{equation}
This relation specifies how an answer should change when the specified coordinate system changes while the physical translation remains fixed.

\subsection{Spatial Understanding in Specified Coordinates}
\label{sec:benchmark_scannet}

As shown in Figure~\ref{fig:benchmark}(b), each sample pairs an annotated RGB image with a task prompt and a geometric ground-truth answer. The six tasks comprise direction selection, vector selection, and vector prediction for both translation and rotation. In translation tasks, models determine the translation vector between two marked objects, whereas in rotation tasks, they determine a single-axis roll, pitch, or yaw rotation indicated by an arc generated around one of the specified coordinate axes. For both task types, selection questions provide four options, while numerical questions require three translation components in meters or roll-pitch-yaw components in radians.

The dataset includes unperturbed coordinate systems following OpenCV, ROS body, OpenGL camera, and Blender world conventions, together with variants generated by rotating the axes and shifting the origin at three perturbation levels. For each sample, we project the specified axes onto the image and compute its ground-truth answer in that coordinate system. The dataset contains 8,000 training samples and 1,000 validation samples from disjoint ScanNet scenes.

\subsection{Manipulation in Specified Coordinates}
\label{sec:benchmark_pusht}

Using a spherical-tipped pusher, the model moves a T-shaped object to a target pose on a tabletop. From an image showing the specified coordinate system, it can query the pusher pose and generate a push through start and end poses. Each pose specifies the XYZ position of the pusher's spherical contact-tip center in centimeters and the pusher's roll-pitch-yaw orientation in radians. Because both poses are expressed in the specified coordinate system, the same push requires different pose parameters when the coordinate definition changes. The simulator converts both poses into world coordinates for execution and returns a new image and execution status for the next decision. The model submits its completion decision from the latest observation.

As shown in Figure~\ref{fig:benchmark}(c), each physical scene has seven coordinate versions, comprising the four fixed conventions and three variants with perturbed axes and shifted origins. Each version is executed and rendered separately. The training split contains 1,286 initial scenes and 9,002 episodes, while validation contains 43 initial scenes and 301 episodes. The splits use disjoint simulation seeds.

\begin{figure*}[t]
    \centering
    \includegraphics[width=0.8\textwidth]{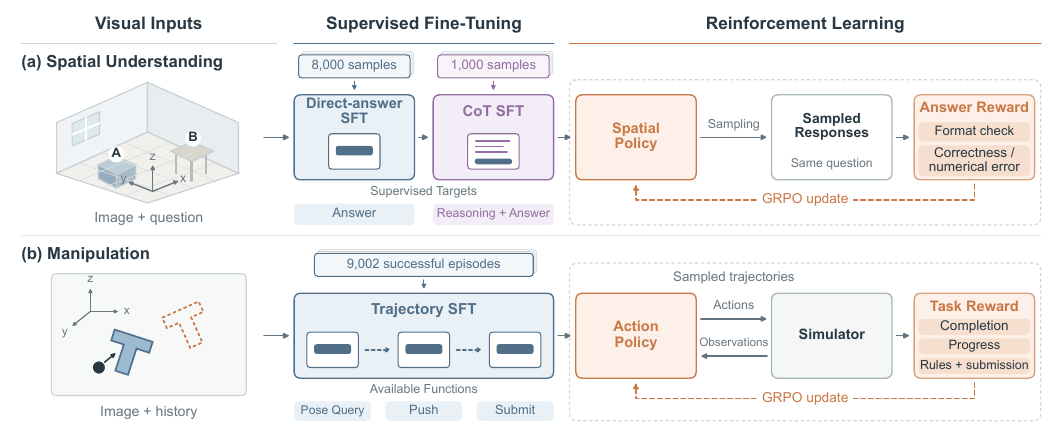}
    \caption{Training pipelines for spatial understanding and manipulation. (a) The spatial understanding model undergoes SFT first on direct answers and then on chain-of-thought reasoning. Reinforcement learning then uses rewards based on output-format validity and answer correctness or numerical error. (b) The manipulation model undergoes SFT on successful action sequences. It then interacts with the simulator during reinforcement learning, with rewards for task completion, progress toward the target, and interaction validity. Both models are optimized with Group Relative Policy Optimization (GRPO) during reinforcement learning.}
    \label{fig:training}
\end{figure*}
\section{Training Pipeline}
\label{sec:training}

We train the open-source model to generate spatial understanding answers and manipulation actions under visually specified coordinate systems. As shown in Figure~\ref{fig:training}, spatial understanding and manipulation use separate models, each trained through supervised fine-tuning (SFT) followed by reinforcement learning (RL). SFT teaches the spatial understanding model to generate geometric answers from scene images and the manipulation model to generate actions from observations in successful episodes. RL optimizes the spatial understanding model using answer correctness and numerical prediction error, and the manipulation model using execution outcomes.

\subsection{Supervised Fine-Tuning}
\label{sec:improvement_sft}

\paragraph{Spatial understanding.}
We first train on 8,000 samples with direct-answer supervision, then continue with chain-of-thought (CoT) supervision on 1,000 samples. Both the reasoning and the original ground-truth answer contribute to the supervised loss. This supervision connects the visual coordinate cues with geometric answers. Generated reasoning undergoes automated review using only the image and question.

\paragraph{Manipulation.}
We perform trajectory SFT on 9,002 successful Push-T episodes. We supervise the model's pose queries, push actions, and submission decisions from images and interaction history. These trajectories teach the model to express actions under the specified coordinates and choose its next action from the observed state. System instructions, user inputs, and tool observations provide context but do not contribute to the prediction loss.

\subsection{Reinforcement Learning with Task Feedback}
\label{sec:improvement_rl}

Starting from the CoT SFT model for spatial understanding and the trajectory SFT model for manipulation, we optimize each model with Group Relative Policy Optimization (GRPO)~\cite{shao2024deepseekmath}. We compare rewards among responses to the same question or trajectories from the same initial state.

\paragraph{Spatial understanding.}
We compute the reward for spatial understanding in two steps. First, we check whether the output contains complete, non-empty CoT reasoning followed by a final answer in the required JSON format. Outputs that fail this check receive zero reward. Second, for valid outputs, we assign reward according to answer correctness for the four selection tasks and numerical prediction error for translation-vector prediction and rotation-vector prediction. For a valid selection response, a correct option receives a reward of one and an incorrect option receives zero. For translation-vector prediction, $d_t$ is the L2 distance between the predicted and target translation vectors, measured in meters. We define the reward $R_{\mathrm{disp}}$ by combining exponential terms at two error scales:
\begin{equation}
    R_{\mathrm{disp}}=\lambda e^{-d_t/\tau_1}+(1-\lambda)e^{-d_t/\tau_2},
    \label{eq:displacement_reward}
\end{equation}
where $\tau_1<\tau_2$ are the two error scales and $\lambda$ controls their relative weights. Both terms increase as the error decreases. The first term, with the smaller scale, emphasizes further improvement when the predicted translation is close to the ground truth. The second term, with the larger scale, decreases more slowly as the error grows, providing feedback even when the prediction is farther away. For rotation-vector prediction, $d_r$ is the L2 distance between the predicted and target roll-pitch-yaw components, measured in radians. The reward $R_{\mathrm{rot}}$ is:
\begin{equation}
    R_{\mathrm{rot}}=(1+d_r)^{-1}.
    \label{eq:rotation_reward}
\end{equation}
It equals one at zero error and decreases continuously as the angular-component error increases.

\paragraph{Manipulation.}
Manipulation is rewarded for successful task completion, improvement in the object's position and orientation, and valid interaction. $R_{\mathrm{success}}$ equals one for successful completion and zero otherwise. $R_{\mathrm{progress}}$ measures progress toward the target by comparing the initial and final object states. This comparison uses the distance between the object and target centers in the tabletop plane and the smallest angular difference between their orientations on the tabletop. $R_{\mathrm{interaction}}$ combines bonuses and penalties for execution and submission. The total reward $R_{\mathrm{manip}}$ is computed as:
\begin{equation}
    R_{\mathrm{manip}} = R_{\mathrm{success}} + R_{\mathrm{progress}} + R_{\mathrm{interaction}}.
    \label{eq:manipulation_reward}
\end{equation}

\begin{table*}[t]
    \centering
    \caption{Accuracy on the spatial understanding validation split of 3DCoordBench. Best in \textbf{bold}, second \underline{underlined}.}
    \label{tab:spatial_main}
    \setlength{\aboverulesep}{0pt}
    \setlength{\belowrulesep}{0pt}
    \begin{tabularx}{\linewidth}{@{}l*{3}{>{\centering\arraybackslash}X}*{3}{>{\centering\arraybackslash}X}c@{}}
        \toprule
        & \multicolumn{3}{c}{Translation} & \multicolumn{3}{c}{Rotation} & \\
        \cmidrule(lr){2-4}\cmidrule(lr){5-7}
        Model & Direction & Vector & Vector & Direction & Vector & Vector & Overall \\
        & selection & selection & prediction  & selection & selection & prediction & \\
        \midrule
        Qwen3.5-4B~\cite{qwen2026qwen35} & 9.68 & 8.06 & 3.97 & 25.81 & 2.42 & 5.95 & 8.20 \\
        Qwen3.5-9B~\cite{qwen2026qwen35} & 43.55 & 54.84 & 11.11 & 34.68 & 2.42 & 1.98 & 20.10 \\
        GPT-5.6 Sol~\cite{openai_gpt56_sol} & 70.16 & 69.35 & 24.21 & 66.94 & 67.74 & 47.22 & 52.00 \\
        GPT-6 Sol~\cite{openai_gpt6_sol} & 65.32 & 79.03 & 22.22 & 66.13 & 62.90 & 38.89 & 49.30 \\
        GPT-6 Astra~\cite{openai_gpt6_astra} & \underline{75.00} & \underline{79.84} & \textbf{43.65} & \underline{95.97} & \underline{96.77} & \underline{77.78} & \underline{73.70} \\
        Ours & \textbf{95.16} & \textbf{99.19} & \underline{41.67} & \textbf{100.00} & \textbf{100.00} & \textbf{92.86} & \textbf{82.80} \\
        \bottomrule
    \end{tabularx}
\end{table*}

\section{Experiments}
\label{sec:experiments}

\subsection{Implementation Details}
\label{sec:implementation}

We use Qwen3.5-9B~\cite{qwen2026qwen35} as the baseline and evaluate spatial understanding on 1,000 validation questions and manipulation on 301 validation episodes. We report per-task and overall accuracy for spatial understanding and success rate for manipulation. Numerical predictions are correct when the L2 error between predicted and ground-truth values is within $0.5\,\mathrm{m}$ for translation vectors or $0.5\,\mathrm{rad}$ for rotation vectors. Manipulation success requires final tabletop position and orientation errors within $2\,\mathrm{cm}$ and $0.10\,\mathrm{rad}$, respectively, valid physical execution, and an explicit successful submission. Each episode allows up to 10 physical actions and 40 tool-call turns.

\subsection{Main Results}
\label{sec:main_results}

\paragraph{Spatial understanding.}
Table~\ref{tab:spatial_main} shows that our model outperforms the baselines in overall accuracy, largely bridging the performance gap between open-source and proprietary models. It exceeds GPT-6 Astra on five tasks, particularly coordinate-based direction and vector selection. Translation-vector prediction requires coordinate comprehension and estimation of relative depth and metric distance from a single image. The remaining gap after SFT and RL may reflect Astra's stronger 3D geometric priors. Despite this gap, our model produces fewer large translation errors than Astra. SFT connects visual coordinate cues with geometric answers, while RL rewards correct selections and accurate numerical predictions, together improving coordinate comprehension and answer accuracy under specified coordinates.

\begin{table}[t]
    \centering
    \caption{Comparison of manipulation success rate on 3DCoordBench. Best in \textbf{bold}, second \underline{underlined}.}
    \label{tab:pusht_main}
    \begin{tabular*}{0.9\linewidth}{@{\extracolsep{\fill}}lc@{}}
        \toprule
        Model & Success rate \\
        \midrule
        Qwen3.5-4B~\cite{qwen2026qwen35} & 0.00 \\
        Qwen3.5-9B~\cite{qwen2026qwen35} & 0.00 \\
        GPT-5.6 Sol~\cite{openai_gpt56_sol} & 5.32 \\
        GPT-6 Sol~\cite{openai_gpt6_sol} & 1.66 \\
        GPT-6 Astra~\cite{openai_gpt6_astra} & \underline{17.61} \\
        Ours & \textbf{40.86} \\
        \bottomrule
    \end{tabular*}
\end{table}

\paragraph{Manipulation.}
Table~\ref{tab:pusht_main} shows that our model outperforms baselines, bridging the gap with proprietary models. Neither Qwen3.5 baselines succeed, whereas ours generates executable coordinate-based actions and submits successful completion decisions. SFT teaches pose queries, pushes, and completion decisions from successful demonstrations. RL rewards task completion, geometric progress, and valid interaction through action execution, improving coordinate-based manipulation.

\begin{table}[t]
    \centering
    \caption{Ablation study of reinforcement learning for manipulation. We report task success rates for trajectory SFT alone and for our final model after reinforcement learning on 3DCoordBench.}
    \label{tab:pusht_stages}
    \begin{tabular*}{0.9\linewidth}{@{\extracolsep{\fill}}lc@{}}
        \toprule
        Stage & Success rate \\
        \midrule
        Trajectory SFT & 33.22 \\
        + RL & \textbf{40.86} \\
        \bottomrule
    \end{tabular*}
\end{table}

\begin{figure*}[t]
    \centering
    \includegraphics[width=0.8\textwidth]{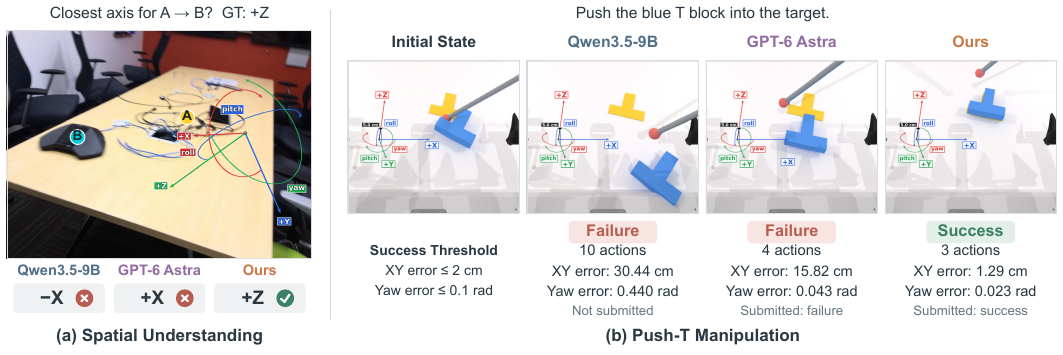}
    \caption{Qualitative comparisons on 3DCoordBench for (a) spatial understanding and (b) manipulation under specified coordinate systems.}
\label{fig:qualitative_results}
\end{figure*}

\begin{table*}[t]
    \centering
    \caption{Ablation study of CoT SFT and reinforcement learning for spatial understanding. Starting from direct-answer SFT, we successively add CoT SFT and reinforcement learning and report accuracy on all six tasks and overall.}
    \label{tab:spatial_stages}
    \setlength{\aboverulesep}{0pt}
    \setlength{\belowrulesep}{0pt}
    \begin{tabularx}{\linewidth}{@{}l*{3}{>{\centering\arraybackslash}X}*{3}{>{\centering\arraybackslash}X}c@{}}
        \toprule
        & \multicolumn{3}{c}{Translation} & \multicolumn{3}{c}{Rotation} & \\
        \cmidrule(lr){2-4}\cmidrule(lr){5-7}
        Stage & Direction & Vector & Vector & Direction & Vector & Vector & Overall \\
        & selection & selection & prediction & selection & selection & prediction & \\
        \midrule
        Direct-answer SFT & 72.58 & 88.71 & 36.51 & 70.16 & 91.94 & 85.32 & 70.80 \\
        + CoT SFT & \textbf{95.16} & \textbf{99.19} & 31.75 & 99.19 & \textbf{100.00} & 84.52 & 78.10 \\
        + RL & \textbf{95.16} & \textbf{99.19} & \textbf{41.67} & \textbf{100.00} & \textbf{100.00} & \textbf{92.86} & \textbf{82.80} \\
        \bottomrule
    \end{tabularx}
\end{table*}

\begin{table*}[!t]
    \centering
    \caption{Spatial understanding accuracy in zero-shot setting on SUN RGB-D.}
    \label{tab:sunrgbd}
    \setlength{\aboverulesep}{0pt}
    \setlength{\belowrulesep}{0pt}
    \begin{tabularx}{\linewidth}{@{}l*{3}{>{\centering\arraybackslash}X}*{3}{>{\centering\arraybackslash}X}c@{}}
        \toprule
        & \multicolumn{3}{c}{Translation} & \multicolumn{3}{c}{Rotation} & \\
        \cmidrule(lr){2-4}\cmidrule(lr){5-7}
        Model & Direction & Vector & Vector & Direction & Vector & Vector & Overall \\
        & selection & selection & prediction & selection & selection & prediction & \\
        \midrule
        Qwen3.5-9B & 39.52 & 55.65 & 9.13 & 29.84 & 20.16 & 4.37 & 21.40 \\
        Ours & \textbf{89.52} & \textbf{98.39} & \textbf{20.24} & \textbf{100.00} & \textbf{100.00} & \textbf{78.17} & \textbf{72.90} \\
        \bottomrule
    \end{tabularx}\end{table*}

\begin{table}[!t]
    \centering
    \caption{Generalization of our spatial understanding model to three 3D spatial benchmarks in zero-shot setting. We compare Qwen3.5-9B with our model on VSI-Bench, BLINK-Spatial, and CV-Bench-3D.}
    \label{tab:external_spatial}
    \resizebox{\linewidth}{!}{%
        \begin{tabular}{@{}lccc@{}}
            \toprule
            Model & VSI-Bench & BLINK-Spatial & CV-Bench-3D \\
            \midrule
            Qwen3.5-9B & 22.21 & 59.47 & 90.33 \\
            Ours & \textbf{25.15} & \textbf{64.04} & \textbf{90.58} \\
            \bottomrule
        \end{tabular}%
    }
\end{table}

\subsection{Ablation Studies}
\label{sec:ablation}

\paragraph{SFT and RL.}
For manipulation, Table~\ref{tab:pusht_stages} shows that RL improves task completion over trajectory SFT. After learning from successful trajectories, our model uses environment interactions and execution-based rewards to improve the outcomes of its action sequences. For spatial understanding, Table~\ref{tab:spatial_stages} presents an ablation study of CoT SFT and reinforcement learning. Compared with direct-answer SFT, CoT SFT improves accuracy on four selection subtasks, with the largest gains in translation- and rotation-direction selection. Selection accuracy is close to 100\% after CoT SFT, leaving limited room for improvement. Reinforcement learning therefore mainly improves the two numerical tasks while retaining high selection accuracy.

\subsection{Qualitative Results}
\label{sec:qualitative}

Figure~\ref{fig:qualitative_results} compares spatial understanding and manipulation under specified coordinate systems. Our model predicts the correct object-relative direction, while Qwen3.5-9B and GPT-6 Astra select incorrect axes. For manipulation, our model satisfies both position and orientation requirements and completes the task, whereas Astra aligns the orientation but leaves a substantial positional error.

\subsection{Generalization}
\label{sec:generalization}

\paragraph{Zero-shot evaluation on SUN RGB-D.}
We evaluate our spatial understanding model trained on 3DCoordBench on SUN RGB-D~\cite{song2015sunrgbd} in a zero-shot setting, without using SUN RGB-D for training or fine-tuning. We construct validation data from SUN RGB-D scenes under specified coordinate systems, following the task definitions and coordinate variations of 3DCoordBench. Table~\ref{tab:sunrgbd} shows improvements over Qwen3.5-9B overall and on every subtask, with larger gains in numerical prediction for rotation than translation. These results demonstrate transfer to new scenes under visually specified coordinate systems without further training.

\paragraph{Zero-shot transfer to 3D spatial benchmarks.}
Table~\ref{tab:external_spatial} shows that, before RL, our CoT SFT model outperforms Qwen3.5-9B on three 3D spatial benchmarks. The score increases from 22.21\% to 25.15\% on VSI-Bench and from 59.47\% to 64.04\% on BLINK-Spatial. Our spatial understanding data improves the model's ability to reason about 3D spatial relations beyond our benchmark's questions.
\section{Conclusion}
\label{sec:conclusion}

We find that correct natural-language descriptions do not ensure correct coordinate-based directions, and that manipulation outcomes can differ across coordinate systems despite identical physical initial states and goals. These findings motivate 3DCoordBench, covering different coordinate conventions and perturbed variants. This design encourages models to follow specified coordinates when generating geometric answers and manipulation actions. We also design a training pipeline combining SFT and RL with our designed rewards to improve robustness across specified coordinate systems. Experiments show that our benchmark improves open-source models' ability to understand spatial relations and perform goal-directed manipulation across specified coordinate systems. Future work will explore more diverse manipulation tasks and real robots.
{
    \small
    \bibliographystyle{ieeenat_fullname}
    \bibliography{main}
}
\end{document}